\pdfoutput=1
\documentclass{article}
\usepackage{iclr2027_conference,times}
\usepackage[T1]{fontenc}
\usepackage[utf8]{inputenc}
\usepackage{amsmath,amssymb,amsthm,mathtools,booktabs,multirow}
\usepackage{graphicx,subcaption,microtype,hyperref,url,enumitem,placeins,float}
\hypersetup{hidelinks}
\usepackage{algorithm,algpseudocode}
\newtheorem{theorem}{Theorem}
\newtheorem{lemma}[theorem]{Lemma}

\newcommand{\E}{\mathbb E}
\newcommand{\PP}{\mathbb P}
\newcommand{\ind}{\mathbf 1}
\newcommand{\kl}{\operatorname{kl}}
\newcommand{\KL}{\operatorname{KL}}
\newcommand{\Var}{\operatorname{Var}}
\newcommand{\eps}{\varepsilon}

\newcommand{\cD}{\mathcal D}
\title{The Cost of Comparing Coupled Generators for LLM-as-a-Judge Evaluation}
\author{Dongsheng Luo \\
School of Computing and Information Systems\\
Singapore Management University\\
\texttt{dsluo@smu.edu.sg}
\And
Wei Cheng \\
Data Science Department\\
NEC Laboratories America\\
\texttt{weicheng@nec-labs.com}}
\iclrfinalcopy
\begin{document}
\maketitle
\begin{abstract}
Pairwise evaluation of language models consumes resources both to generate
responses and to judge their quality. Coupled sampling offers a way to reduce
this cost by sharing randomness across generators. We study how to use this
shared randomness to estimate the independent-output win probability at a
target precision. Our approach compares outputs across independent coupled
pairs. When both pairs contain matching responses, symmetry determines the
average comparison score and the judgment is skipped. We combine this
construction with adaptive stopping and characterize its generation and
judgment costs in terms of the probability that coupled outputs differ.
The analysis reveals a linear dependence for generation and a quadratic
dependence for judgment when the error tolerance is small
relative to this probability. Lower bounds establish
both dependencies on the same instances.
On E2E and CommonGen, the proposed method uses up to 59\% fewer generated responses and 89\% fewer distinct judgments than the best independent baselines at the same target precision.
\end{abstract}

\section{Introduction}
Language models are repeatedly evaluated as their weights, decoding settings,
and numerical precision change. A common way to compare two configurations
is to generate a response from each on the same prompt and ask a judge which
response it prefers \citep{zheng2023judging,chiang2024arena}.
With the generators and judge fixed, repeating the comparison on
independently drawn responses estimates the independent-output win probability.
Obtaining a precise estimate requires
many generated responses and many judgments, making evaluation a substantial
part of the cost of model development \citep{polo2024tiny,wu2026efficient}.

Shared sampling randomness offers a way to reuse information across the two
generators \citep{glasserman2004montecarlo}. For example, identical generators supplied with the same random
inputs produce identical responses. Nearby configurations also frequently
agree under coupled token generation \citep{benz2026coupled}. Such agreement
is directly observable and suggests a way to save judgments.

\begin{figure}[t]
\centering
\captionsetup[subfigure]{font=small,labelfont=normalfont,justification=centering,skip=3pt}
\begin{subfigure}[t]{.325\linewidth}
\centering
\includegraphics[width=\linewidth]{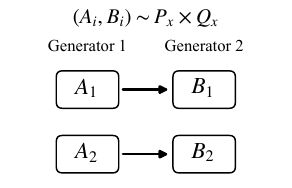}
\caption{Independent sampling}\label{fig:independent-sampling}
\end{subfigure}\hfill
\begin{subfigure}[t]{.325\linewidth}
\centering
\includegraphics[width=\linewidth]{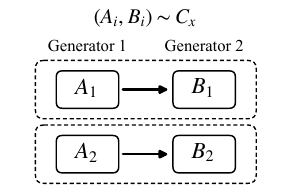}
\caption{Within-pair comparison}\label{fig:within-pair}
\end{subfigure}\hfill
\begin{subfigure}[t]{.325\linewidth}
\centering
\includegraphics[width=\linewidth]{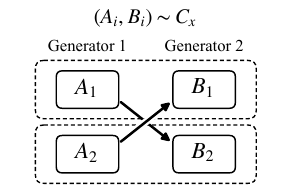}
\caption{Crossed comparison}\label{fig:crossed-comparison}
\end{subfigure}
\caption{All responses share a prompt $x$.
$A_i$ and $B_i$ come from Generator~1 and Generator~2, with
response distributions $P_x$ and $Q_x$, respectively.
The subscript $i$ indexes pairs, which are sampled independently
at the fixed prompt.
Each pair has distribution $P_x\times Q_x$ in
\subref{fig:independent-sampling} and coupled joint distribution $C_x$
in \subref{fig:within-pair} and \subref{fig:crossed-comparison}.
Arrows indicate comparisons, and dashed boxes enclose coupled pairs.
\subref{fig:independent-sampling} Independent sampling is unbiased but costly.
\subref{fig:within-pair} Within-pair comparison can be biased.
\subref{fig:crossed-comparison} Crossed comparison is unbiased and uses agreement to reduce generation and
judgment costs at the same target precision.}
\label{fig:principle}
\end{figure}

The challenge is to use this agreement while preserving
this win probability. Coupling preserves each generator's response distribution but
changes the joint distribution of their outputs. The within-pair comparison in
Figure~\ref{fig:principle}\subref{fig:within-pair}, which directly judges each coupled pair, can therefore
estimate a different probability, and the resulting preference can reverse
\citep{benz2026coupled}.
This distinction between a paired comparison and a marginal relative effect
also appears in paired-sample inference
\citep{munzel1999paired,konietschke2012paired}.

To address this challenge, we introduce crossed comparison with
adaptive stopping. We draw two independent coupled pairs at the same prompt
and compare each first-generator response with the second-generator response
in the other pair. Each such comparison in
Figure~\ref{fig:principle}\subref{fig:crossed-comparison}
uses independently drawn
responses, preserving the same win probability. When both coupled pairs
contain matching responses, the two comparisons reverse one another.
Because comparison scores are symmetrized over both
presentation orders, the two scores average to exactly half
credit. This lets us skip both judgments, a shortcut we call cancellation. Agreement bounds both score variance and
the frequency of judgments. We further incorporate a betting-based stopping
rule \citep{waudby2024betting} that uses the observed scores to determine
when the requested accuracy and confidence have been reached. Together, these steps
use agreement to save generated responses and judgments.

Our contributions are summarized as follows.
\begin{itemize}[leftmargin=*,itemsep=3pt,topsep=4pt,beginpenalty=10000]
\item  We formulate the cost of
estimating the independent-output win probability from coupled samples at a
prescribed accuracy and confidence, treating generation and judgment as
separate resources.
\item We develop crossed comparison with
adaptive stopping and establish generation and judgment cost bounds.
When the error tolerance is small relative to the probability that
coupled outputs differ, the leading terms of the generation and judgment
bounds depend linearly and quadratically on this probability, respectively. Lower bounds establish
both dependencies on the same hard instance.
\item We conduct experiments on E2E,
CommonGen, and WildBench to empirically evaluate resource savings across
models and judges. On E2E and CommonGen, the method uses up to 59\% fewer
generated responses and 89\% fewer distinct judgments than the best
independent baselines at the same target precision. Ablations isolate the
sources of savings, and online evaluation measures resource use during
generation, judgment, and stopping.
\end{itemize}

\section{Crossed comparison}\label{sec:model}
\subsection{Problem formulation}\label{sec:problem-setup}
Let $X\sim\cD$ denote a prompt and let $P_x,Q_x$ be the two generators'
response distributions at prompt $x$. For responses $a$ and $b$ to prompt $x$, we use a
fixed comparator $h_x(a,b)\in[0,1]$, where higher values favor the first response.
We evaluate both presentation orders and average the judge's first score with
one minus its reversed score, so both terms give credit to $a$.
Swapping the responses then complements the score, giving
\begin{equation}
h_x(a,b)+h_x(b,a)=1.\label{eq:antisym}
\end{equation}
In particular, identical responses receive half credit, i.e., $h_x(a,a)=1/2$. The comparison target is
the independent-output win probability
\begin{equation}
W=\E_X\E_{A\sim P_X,\,B\sim Q_X}h_X(A,B),\qquad A\perp B\mid X.
\label{eq:target}
\end{equation}
Figure~\ref{fig:principle}\subref{fig:independent-sampling} illustrates
the independent sampling that defines $W$.
This probability averages independent comparisons within a prompt and then
averages over prompts. To estimate this target more efficiently,
we explore the use of coupled sampling. Specifically, we share randomness
between the two generators and exploit agreement in their outputs to reduce
generation and judgment costs. Formally, a coupled call draws $(A,B)\sim C_x$, where $C_x$ is the joint distribution of the response pair, with
$A\sim P_x$ and $B\sim Q_x$.
At a fixed prompt, we draw pairs independently, while
allowing dependence within each pair.
For text, equality refers to the complete decoded response, including
whitespace. The generators, coupling, comparator, and prompt distribution
are fixed throughout an evaluation.

For language models that share a token vocabulary, each generator adds the same fresh Gumbel vector
to its own temperature-scaled logits and selects the largest entry at each
token position. Histories and stopping decisions remain separate.

\subsection{Crossed score}\label{sec:crossed-score}
As illustrated in Figure~\ref{fig:principle}\subref{fig:within-pair},
a natural approach is to judge the two responses within each
coupled pair and average their scores. Their dependence can make this average
biased for the independent-output target $W$.

\paragraph{Example.}
Consider a fixed prompt with responses ordered by quality as
$0<1<2<3$, where the higher-quality response wins. A coupled call returns
$(2,1)$ with probability $2/3$ and $(0,3)$ with probability $1/3$.
Within-pair comparison favors the first generator with win probability $2/3$.
With independent draws, it wins only when its response is $2$ and the other
response is $1$, so $W=(2/3)^2=4/9<1/2$. Thus the preferred generator reverses.
Appendix~\ref{app:coupling-reversal} shows that this reversal can also occur
with arbitrarily high agreement.

We propose an unbiased crossed score for $W$ by comparing responses
across independent coupled pairs, as illustrated in
Figure~\ref{fig:principle}\subref{fig:crossed-comparison}.
Draw a fresh prompt and two independent coupled pairs at that prompt. We
call these four responses a block and define its score and activity indicator by
\begin{equation}
T=\frac{h_X(A_1,B_2)+h_X(A_2,B_1)}2,
\qquad Z=\ind\{A_1\ne B_1\text{ or }A_2\ne B_2\}.\label{eq:crossed}
\end{equation}
Each crossed edge, $(A_1,B_2)$ or $(A_2,B_1)$, has
conditional distribution $P_X\times Q_X$, so its
expected score is the independent-output
win probability at that prompt.
For the example above, $T=1$ only when both coupled calls return
$(2,1)$. Otherwise $T=0$, with a mixed block comparing $(2,3)$ and $(0,1)$,
both losses. Thus $\E T=(2/3)^2=4/9=W$.

If $Z=0$, the
original pairs have the form $(a,a)$ and $(b,b)$. Their crossed score is
$[h_X(a,b)+h_X(b,a)]/2=1/2$ by Eq.~\eqref{eq:antisym}. This cancellation lets us record the score without judgment.
On an active block ($Z=1$), we evaluate
the crossed edges, reusing identity values and previously obtained comparisons.
For example, under the quality order $a<b<c$, pairs $(b,b)$ and $(c,a)$
give two winning crossed edges and a score of one. Replacing the second pair
by $(c,b)$ makes one edge an identity, leaving a single judgment to determine
the score. Together with the double-match case,
these examples give blocks requiring two, one, or zero judgments.

To relate agreement to evaluation cost, we define the mismatch
probability under the coupling
\begin{equation}
q_x=\PP_{C_x}(A\ne B),\qquad q=\E_Xq_X.\label{eq:mismatch}
\end{equation}
Let $J_{\rm block}$ denote the number of comparator evaluations, or judgments,
used to score one block.
The following lemma links the mismatch probability to score
variance and judgment cost.

\begin{lemma}[Two savings from agreement]\label{lem:crossed}
Let $p=\PP(Z=1)=\E_X(2q_X-q_X^2)$. Then
\begin{equation}
q\le p\le2q,\quad \E T=W,\quad \Var(T)\le p/4,
\quad J_{\rm block}\le2Z.\label{eq:crossedbound}
\end{equation}
\end{lemma}
\begin{proof}
Conditional independence gives $\PP(Z=1\mid X)=2q_X-q_X^2$.
Crossed marginals give the expectation. Since $T\in[0,1]$ and equals $1/2$
when $Z=0$, $\Var(T)\le\E(T-1/2)^2\le\E Z/4$.
Only active blocks can require judgments, at most one for each
of the two crossed edges.
\end{proof}

\subsection{Agreement and score variance}\label{sec:mechanism}
Lemma~\ref{lem:crossed} shows how agreement bounds both the score variance
and the judgment frequency. To describe the
variance more precisely, let $d=W-1/2$ and
$a_2=\E[(T-1/2)^2\mid Z=1]$, with $a_2=0$ when $p=0$. Inactive blocks have
zero deviation from half credit, giving
\begin{equation}
v:=\Var(T)=p\,a_2-d^2,\qquad 0\le a_2\le1/4.
\label{eq:activevariance}
\end{equation}
Here $p$ describes how often a block is active, and $a_2$ describes how far
its score lies from half credit when it is active. Frequent agreement reduces
the first factor, and concentration of active block scores around half credit reduces the second.
Substituting $a_2\le1/4$ recovers the variance bound in the lemma.

The two savings in Lemma~\ref{lem:crossed} enter the two
resource costs differently. For a fixed sample of
$n$ blocks, the method returns $4n$ outputs and requests at most $2pn$
judgments in expectation. Bernstein's inequality relates the number of
blocks required for error tolerance $\eps$ and failure probability
$\delta$ to
$(v+\eps)\eps^{-2}\log(1/\delta)$. The variance bound thus supplies one
mismatch factor in the generation cost, and the judgment frequency supplies
a second factor in the judgment cost.

\section{Adaptive evaluation and resource complexity}\label{sec:algorithm}
Since the Bernstein sample size depends on the unknown variance $v$,
we choose the stopping time from the observed scores and bound
the total generation and judgment costs.
An evaluation receives an error tolerance $\eps$ and a failure probability
$\delta$. It collects blocks until a stopping time $N$ and returns an estimate
$\widehat W$ satisfying
$\PP(|\widehat W-W|>\eps)\le\delta$.
We measure its cost by the number $G$ of coupled generation calls and the
number $J$ of comparator evaluations. A crossed block uses two coupled calls
and returns four responses. Thus $G=2N$ and the number of generated responses
is $2G$. 

\subsection{A stopping rule for bounded scores}
We use a betting construction for bounded means \citep{waudby2024betting}.
We write the rule for a general block score $S$ so that it applies
to estimators with different score ranges.
For a score $S\in[\ell,\ell+R]$ with mean $W$, where $\ell$ is the lower bound and $R>0$
is the range width, define $Y=(S-\ell)/R$ and $e=\eps/R$.
Here $Y$ is the normalized block score in $[0,1]$, and $e$ is the
error tolerance for its mean.
For crossed comparison, $S=T$, $\ell=0$, and $R=1$, so
$Y=T$ and $e=\eps$.
We write $Y_i$ for the normalized score of block $i$ and use
$K=\lceil\log_2(1/e)\rceil+1$ bet sizes $2^{-j}$, which range from $1/2$ down to the scale of $e$.
Given a candidate value $m\in[0,1]$ of the mean of $Y$,
we define
\begin{equation}
M_n^\pm(m)=\frac1K\sum_{j=1}^K\prod_{i=1}^n
[1\pm2^{-j}(Y_i-m)].\label{eq:mainmixture}
\end{equation}
The betting mixtures $M_n^+(m)$ and $M_n^-(m)$ accumulate evidence
that the mean of $Y$ is above or below $m$, respectively. Each averages
$K$ betting processes with different bet sizes.
We test candidate means below and above the running average
$\bar Y_n$ of the first $n$ normalized scores.
At an inspection time, the lower check passes if
$M_n^+(\bar Y_n-e)\ge4/\delta$ and the upper check passes if
$M_n^-(\bar Y_n+e)\ge4/\delta$. An endpoint at or beyond the boundary of $[0,1]$ automatically
passes its check. Both checks passing certifies the requested precision.
We cap sampling at $n_H=\lceil\log(4/\delta)/(2e^2)\rceil$
blocks to guarantee termination. Hoeffding's inequality
\citep{hoeffding1963probability} bounds the probability of error exceeding $e$
at this cap by $\delta/2$.
The early checks and the cap each receive half of the failure budget.
The rule returns $\widehat W=\ell+R\bar Y_N$, and for crossed comparison it gives
the following procedure.

\begingroup
\setlength{\fboxsep}{6pt}
\setlength{\fboxrule}{0.4pt}
\noindent\fbox{%
\begin{minipage}{\dimexpr\linewidth-2\fboxsep-2\fboxrule\relax}
\textbf{Crossed comparison with adaptive stopping}\par
\begin{enumerate}[leftmargin=*,itemsep=2pt,topsep=4pt]
\item Sample a fresh prompt and two independent coupled pairs at that prompt.
\item Record half credit if both pairs match. Otherwise evaluate the crossed
score, filling in known identities and cached comparisons.
\item Inspect the two confidence checks every $\tau$ blocks. Stop when both pass,
or at the cap $n_H$.
Return the mean of the recorded block scores.
\end{enumerate}
\end{minipage}%
}\par
\endgroup
Algorithm~\ref{alg:crossed-adaptive} in
Appendix~\ref{app:algorithm} gives the complete procedure.
The bet sizes and inspection schedule are fixed before sampling.
The observed scores determine the stopping time.

We now establish the accuracy guarantee and bound the expected
number of blocks collected before stopping. For crossed comparison, this
yields separate bounds on generation and judgment costs. Formally, we have
the following result.

\begin{theorem}[Accuracy and expected stopping cost]\label{thm:sequential}
For iid scores $Y_i\in[0,1]$ with mean $\mu$ ($\mu=W$ for crossed comparison)
and variance $v$, the stopping rule
satisfies $\PP(|\bar Y_N-\mu|>e)\le\delta$. If $0<e,\delta\le1/4$ and
$L=\log(4K/\delta)$, then
\begin{equation}
\E N\le C\frac{v+e}{e^2}L+2\tau\label{eq:stoppingcost}
\end{equation}
for a universal constant $C$. In particular, crossed comparison satisfies
\begin{equation}
\E G=O\!\left(\frac{q+\eps}{\eps^2}L+\tau\right),\qquad
\E J=O\!\left(\frac{q(q+\eps)}{\eps^2}L+q\tau\right).
\label{eq:practicalcost}
\end{equation}
At $q=0$ it uses no judgments.
\end{theorem}

Theorem~\ref{thm:sequential} captures two sources of savings.
Lower score variance reduces the sampling requirement, while agreement
further reduces the judgment cost.
Let $Z_i$ denote the activity indicator of block $i$.
For the judgment cost, Lemma~\ref{lem:crossed} and bounded optional stopping give
$\E J\le2\E\sum_{i=1}^NZ_i=2p\E N$.
Combining this bound with Eq.~\eqref{eq:stoppingcost} and
$v\le p/4\le q/2$ gives Eq.~\eqref{eq:practicalcost}.
For accuracy, each betting mixture evaluated at the true mean $\mu$
is a nonnegative martingale, which controls erroneous early stopping.
Proofs of the accuracy and expected-cost bounds are shown in Appendix~\ref{app:sequential}.

\subsection{Generation and judgment lower bounds}\label{sec:limits}
The upper bounds in Eq.~\eqref{eq:practicalcost} show what our
method can achieve. We next ask whether any method can improve their
dependence on agreement and target precision.
The following lower bound establishes that both mismatch
powers are necessary for uniform accuracy, even when the comparator follows
a strict quality ranking.

\begin{theorem}[Same-instance lower bound]\label{thm:lower}
For $q\in(0,1]$, $0<\eps\le q/64$, and $0<\delta\le1/16$, there is a finite family of instances
with mismatch probability $q$ and comparators induced by strict scalar quality rankings
such that every algorithm satisfying
$\PP(|\widehat W-W|>\eps)\le\delta$ on every instance in the family
has an instance with
\begin{equation}
\E G\ge c_G\frac q{\eps^2}\log(1/\delta),\qquad
\E J\ge c_J\frac{q^2}{\eps^2}\log(1/\delta).
\label{eq:lower}
\end{equation}
Here $c_G,c_J>0$ are universal constants. The algorithm may know $q$,
adapt its generation calls and comparator evaluations, and compare arbitrary
outputs, including outputs it has not generated. The finite set of possible responses may grow
with $q/\eps$ and $\log(1/\delta)$.
\end{theorem}

The construction places two unknown quantities in the same comparison
problem. A probability parameter controls the mass of two responses with
known quality. A hidden binary vector controls the ranks of another collection
of responses relative to an anchor. Generation reveals the first quantity,
and judgment reveals the second. Each quantity changes the independent-output
win probability. An adaptive change-of-measure argument bounds the
information obtained from each access \citep{kaufmann2016complexity}.
The generation bound holds on every instance in a base family
with balanced vectors and $W=1/2$.
The judgment bound holds on average over this family, so one instance satisfies
both inequalities. Appendix~\ref{app:lower} gives the construction and proof.

For $\eps$ small relative to $q$, the leading terms of the upper and lower bounds have the same
powers of $q$ and $\eps$. The generation bounds scale as $q/\eps^2$ and the judgment bounds as
$q^2/\eps^2$. The sequential upper bound carries the factor
$L=\log(4K/\delta)$, while the lower bound carries $\log(1/\delta)$.
The common hard instance gives the two statements a joint interpretation.
An evaluator needs enough generated outputs to learn their frequencies and
enough comparisons to learn their quality. Coupling reduces both requirements
through agreement.

\FloatBarrier
\section{Experiments}\label{sec:experiments}
We compare generation and judgment costs under adaptive stopping, isolate
the contribution of cancellation, and examine the gains across model changes.
We then run generation and judgment inside an online evaluation loop.

\subsection{Experimental setup}\label{sec:setup}

\paragraph{Datasets, models, and judges.}
We compare sampling at temperature $0.70$ (first generator)
with $0.75$ (second generator) for three Qwen2.5-Instruct
sizes \citep{qwen2024qwen25} and Mistral Small 3 \citep{mistral2025small}
on E2E \citep{novikova2017e2e} and CommonGen \citep{lin2020commongen}.
We draw 16 coupled pairs per prompt on the same 64 prompts across models
within each dataset, with a 64-token generation cap.
Shared Gumbel vectors couple next-token samples while preserving each
generator's marginal distribution \citep{oberst2019counterfactual,benz2026coupled}.
Vectors are independent across positions and coupled pairs.
Qwen2.5-7B-Instruct (hereafter Qwen2.5-7B) and Haiku 5.5
score every pair of distinct recorded responses within a prompt
in both orders. Each judge's scores define its target $W_{\rm pool}$,
the win probability for a uniformly drawn prompt and independent uniform
draws from each generator's recorded responses at that prompt.
We also evaluate Mistral 24B on WildBench with four judges.
Each evaluation trial replays the recorded response pool, sampling
prompts and then coupled pairs or individual responses uniformly with
replacement according to the method, and estimates $W_{\rm pool}$.
Its estimation error is the returned estimate minus this target.

\paragraph{Baselines.}
We compare the default method, Crossed 2, which crosses two coupled pairs per block,
with Independent 1, 2, and 4. For group size $k$, each
baseline draws $k$ independent responses from each generator at a fresh
prompt and averages all $k^2$ comparisons. Each block uses $2k$ responses,
giving Independent 2 and Crossed 2 the same response count.
We denote the block score of Independent 2 by $I_2$.
We also evaluate Coupled 4 and Lazy reference as variants.
Appendix~\ref{app:baselines} gives the variance formulas.
All methods use the same stopping rule with failure probability $\delta=.05$
and inspection spacing $\tau=64$ blocks.
Tables~\ref{tab:primary}, \ref{tab:checkpoints}, \ref{tab:additionalcost}, and~\ref{tab:wildbench-cost} use
$\eps=.02$ and 256 trials per method and condition.
Appendix~\ref{app:experiments} details prompts, generation settings,
and judging. Appendix~\ref{app:experimental-results} gives
additional analyses and results.

\paragraph{Resource accounting.}
We count every response sampled before stopping. One symmetrized judgment
uses two judge inputs, one for each presentation order. The judge receives
anonymous responses. We average its first decision and the complemented
reverse decision to define the comparison score. Each run starts with
an empty cache and obtains values through its requested comparisons.
Requested comparisons count queries before caching. Distinct judgments
count the first query for each prompt and unordered pair of full responses.
Identity scores and reversed-edge cancellations are free for all applicable
methods, including independent all-pairs averages.

\begin{table}[t]
\centering
\caption{Resource costs on E2E and CommonGen at $\eps=.02$ and $\delta=.05$,
averaged over 256 trials.
Reductions compare Crossed 2 with the lowest independent mean for each resource.
Models are Qwen2.5-Instruct (0.5B, 1.5B, 7B) and Mistral Small 3 (24B).}
\label{tab:primary}
\fontsize{8}{10}\selectfont
\setlength{\tabcolsep}{1.05pt}
\renewcommand{\arraystretch}{1.16}
\resizebox{.99\linewidth}{!}{%
\begin{tabular}{@{}l@{\hspace{4pt}}*{4}{c}@{\hspace{3.5pt}}*{4}{c}@{\hspace{11pt}}*{4}{c}@{\hspace{3.5pt}}*{4}{c}@{}}
\toprule
 & \multicolumn{8}{c}{\textbf{Generated responses}} & \multicolumn{8}{c}{\textbf{Distinct judgments}}\\
\cmidrule(lr){2-9}\cmidrule(l){10-17}
 & \multicolumn{4}{c}{E2E} & \multicolumn{4}{c}{CommonGen} & \multicolumn{4}{c}{E2E} & \multicolumn{4}{c}{CommonGen}\\
\cmidrule(lr){2-5}\cmidrule(lr){6-9}\cmidrule(lr){10-13}\cmidrule(l){14-17}
Method & 0.5B & 1.5B & 7B & 24B & 0.5B & 1.5B & 7B & 24B & 0.5B & 1.5B & 7B & 24B & 0.5B & 1.5B & 7B & 24B\\
\midrule
\multicolumn{17}{@{}l}{\textbf{Qwen2.5-7B judge}}\\
\specialrule{.3pt}{1.5pt}{1.5pt}
\multicolumn{17}{@{}l}{\textit{Baselines}}\\
\hspace{4pt}Independent 1 & 10,925 & 8,597 & 5,580 & 7,836 & 10,956 & 10,112 & 7,845 & 9,713 & 4,211 & 3,106 & 1,385 & 2,557 & 4,352 & 3,983 & 2,281 & 3,745\\
\hspace{4pt}Independent 2 & 9,893 & 7,714 & 4,924 & 6,823 & 10,347 & 9,126 & 6,880 & 8,821 & 6,216 & 4,563 & 1,919 & 3,606 & 6,702 & 5,944 & 3,138 & 5,575\\
\hspace{4pt}Independent 4 & 9,696 & 7,898 & 6,690 & 7,528 & 10,192 & 8,974 & 7,560 & 8,758 & 8,624 & 6,537 & 3,004 & 5,285 & 9,386 & 8,379 & 4,406 & 7,848\\
\specialrule{.3pt}{1.5pt}{1.5pt}
\multicolumn{17}{@{}l}{\textit{Variants}}\\
\hspace{4pt}Coupled 4 & 6,194 & 5,656 & 5,614 & 5,632 & 6,658 & 6,144 & 5,632 & 6,140 & 3,990 & 2,669 & 753 & 1,991 & 4,872 & 3,948 & 1,206 & 3,521\\
\hspace{4pt}Lazy reference & 5,531 & 3,971 & 2,930 & 3,530 & 7,127 & 5,017 & 3,160 & 4,603 & 1,689 & 894 & 203 & 607 & 2,475 & 1,519 & 343 & 1,252\\
\specialrule{.4pt}{1.5pt}{1.5pt}
\textbf{Crossed 2 (default)} & \textbf{4,443} & \textbf{3,448} & \textbf{2,816} & \textbf{3,212} & \textbf{5,323} & \textbf{4,095} & \textbf{3,003} & \textbf{3,875} & \textbf{1,295} & \textbf{743} & \textbf{192} & \textbf{531} & \textbf{1,751} & \textbf{1,191} & \textbf{318} & \textbf{1,013}\\
\hspace{4pt}\textit{Reduction (\%)} & \textit{54.2} & \textit{55.3} & \textit{42.8} & \textit{52.9} & \textit{47.8} & \textit{54.4} & \textit{56.4} & \textit{55.8} & \textit{69.2} & \textit{76.1} & \textit{86.1} & \textit{79.2} & \textit{59.8} & \textit{70.1} & \textit{86.1} & \textit{72.9}\\
\midrule
\multicolumn{17}{@{}l}{\textbf{Claude Haiku 5.5 judge}}\\
\specialrule{.3pt}{1.5pt}{1.5pt}
\multicolumn{17}{@{}l}{\textit{Baselines}}\\
\hspace{4pt}Independent 1 & 10,956 & 10,405 & 7,902 & 9,437 & 10,956 & 9,813 & 7,520 & 9,167 & 4,221 & 3,600 & 1,753 & 2,934 & 4,352 & 3,887 & 2,215 & 3,575\\
\hspace{4pt}Independent 2 & 10,508 & 9,201 & 6,743 & 8,575 & 10,183 & 8,878 & 6,399 & 8,106 & 6,474 & 5,136 & 2,312 & 4,173 & 6,630 & 5,830 & 3,001 & 5,254\\
\hspace{4pt}Independent 4 & 10,192 & 8,876 & 7,444 & 8,452 & 10,004 & 8,670 & 7,274 & 8,116 & 8,846 & 6,944 & 3,138 & 5,588 & 9,294 & 8,222 & 4,332 & 7,533\\
\specialrule{.3pt}{1.5pt}{1.5pt}
\multicolumn{17}{@{}l}{\textit{Variants}}\\
\hspace{4pt}Coupled 4 & 6,538 & 6,070 & 5,632 & 5,686 & 6,656 & 6,144 & 5,632 & 6,030 & 4,159 & 2,818 & 754 & 2,005 & 4,871 & 3,948 & 1,206 & 3,470\\
\hspace{4pt}Lazy reference & 6,465 & 4,466 & 3,004 & 3,833 & 7,480 & 5,278 & 3,202 & 4,551 & 1,947 & 997 & 208 & 655 & 2,584 & 1,591 & 347 & 1,239\\
\specialrule{.4pt}{1.5pt}{1.5pt}
\textbf{Crossed 2 (default)} & \textbf{5,055} & \textbf{3,867} & \textbf{2,857} & \textbf{3,450} & \textbf{5,458} & \textbf{4,244} & \textbf{3,029} & \textbf{3,805} & \textbf{1,460} & \textbf{827} & \textbf{195} & \textbf{568} & \textbf{1,793} & \textbf{1,232} & \textbf{320} & \textbf{996}\\
\hspace{4pt}\textit{Reduction (\%)} & \textit{50.4} & \textit{56.4} & \textit{57.6} & \textit{59.2} & \textit{45.4} & \textit{51.0} & \textit{52.7} & \textit{53.1} & \textit{65.4} & \textit{77.0} & \textit{88.9} & \textit{80.7} & \textit{58.8} & \textit{68.3} & \textit{85.5} & \textit{72.1}\\
\bottomrule
\end{tabular}%
}
\end{table}

\subsection{Main results}\label{sec:designchoices}
We first compare Crossed 2 with Independent 1, 2, and 4 on E2E and CommonGen
at the same target precision.
As shown in Table~\ref{tab:primary}, Crossed 2 uses fewer generated
responses and distinct judgments than all three baselines in every setting.
Specifically, relative to the lowest independent mean for each resource,
Crossed 2 reduces generated responses by $42.8$--$59.2\%$ and distinct
judgments by $58.8$--$88.9\%$.

We next compare the reference-difference and group-size variants to examine
how estimator construction and group size affect these resource costs.

\paragraph{Reference-difference estimator.}
To examine the benefit of crossing two coupled pairs, we compare
Crossed 2 with Lazy reference. Lazy reference draws a coupled response pair
and assigns half credit when its responses match. On a mismatch, it draws an independent
response from the second generator and adds the difference between the two
responses' scores against that reference to half credit. This estimates the same
independent-output win probability using $2+q$ responses per block on
average. The crossed score equals the average of two Lazy reference
scores, each using the other pair's second response as the reference. The two
reference-comparison scores sum to one by Eq.~\eqref{eq:antisym} and offset
the two half credits, so the crossed score needs no reference comparison
and lies in $[0,1]$.
Appendix~\ref{app:reference-difference} gives the construction and bounds.
As shown in Table~\ref{tab:primary}, Crossed 2 saves both resources over
Lazy reference for every model, dataset, and judge at $\eps=.02$.
Specifically, it uses $3.9$--$27.0\%$ fewer generated responses
and $5.6$--$30.6\%$ fewer distinct judgments.

\paragraph{Group size.}
To assess how group size affects cost, we compare Crossed 2 with Coupled 4.
This variant draws four independent coupled pairs and averages
the comparisons across different pairs. A block uses eight responses,
compared with four for Crossed 2.
Appendix~\ref{app:grouped-comparison} gives the grouped estimator and its
variance. As shown in Table~\ref{tab:primary}, Crossed 2 uses fewer generated
responses and distinct judgments than Coupled 4 in every setting at
$\eps=.02$. Appendix~\ref{app:precision-tradeoffs}
examines target precision and relative generation and judgment prices.

\subsection{Generator analysis}\label{sec:generator-analysis}\label{sec:checkpoints}
To examine savings under generator changes, we study fine-tuning
checkpoints, numerical precision, response length, and sampling temperature.

\paragraph{Fine-tuning checkpoints.}
To evaluate the cost of comparing models after a training update,
we compare checkpoints saved after epochs 1 (first generator)
and 2 (second generator) of a single supervised
fine-tuning run of Qwen2.5-1.5B-Instruct. Both checkpoints use temperature
$0.70$. We evaluate them on E2E and CommonGen with the same baselines,
variants, Qwen2.5-7B and Haiku judges, and stopping settings.
Appendix~\ref{app:checkpoint-protocol} gives the training details.

\begin{table}[t]
\centering
\caption{Resource costs for comparing epoch 1 and epoch 2 of
Qwen2.5-1.5B-Instruct at the same temperature. CG denotes CommonGen.
Reductions compare Crossed 2 with the lowest independent mean for each resource.}
\label{tab:checkpoints}
\fontsize{9}{10}\selectfont
\setlength{\tabcolsep}{3pt}
\renewcommand{\arraystretch}{1.04}
\resizebox{.99\linewidth}{!}{%
\begin{tabular}{@{}l@{\hspace{5pt}}*{4}{c}@{\hspace{11pt}}*{4}{c}@{}}
\toprule
 & \multicolumn{4}{c}{\textbf{Generated responses}} & \multicolumn{4}{c}{\textbf{Distinct judgments}}\\
\cmidrule(lr){2-5}\cmidrule(l){6-9}
 & \multicolumn{2}{c}{Qwen2.5-7B judge} & \multicolumn{2}{c}{Haiku 5.5 judge} & \multicolumn{2}{c}{Qwen2.5-7B judge} & \multicolumn{2}{c}{Haiku 5.5 judge}\\
\cmidrule(lr){2-3}\cmidrule(lr){4-5}\cmidrule(lr){6-7}\cmidrule(l){8-9}
Method & E2E & CG & E2E & CG & E2E & CG & E2E & CG\\
\midrule
\multicolumn{9}{@{}l}{\textit{Baselines}}\\
\hspace{4pt}Independent 1 & 10,093 & 10,956 & 10,956 & 10,956 & 4,113 & 4,514 & 4,402 & 4,514\\
\hspace{4pt}Independent 2 & 9,174 & 10,376 & 11,270 & 10,196 & 6,262 & 7,066 & 7,252 & 6,977\\
\hspace{4pt}Independent 4 & 9,132 & 10,530 & 11,408 & 10,186 & 9,105 & 10,223 & 10,291 & 10,038\\
\specialrule{.3pt}{1.5pt}{1.5pt}
\multicolumn{9}{@{}l}{\textit{Variants}}\\
\hspace{4pt}Coupled 4 & 7,118 & 7,876 & 8,482 & 7,854 & 6,264 & 6,857 & 7,096 & 6,843\\
\hspace{4pt}Lazy reference & 10,882 & 12,235 & 14,402 & 12,561 & 4,859 & 5,353 & 6,107 & 5,469\\
\specialrule{.4pt}{1.5pt}{1.5pt}
\textbf{Crossed 2 (default)} & 6,940 & 8,198 & 9,167 & 8,403 & 2,763 & 3,235 & 3,525 & 3,307\\
\hspace{4pt}\textit{Reduction (\%)} & \textit{24.0} & \textit{21.0} & \textit{16.3} & \textit{17.5} & \textit{32.8} & \textit{28.3} & \textit{19.9} & \textit{26.7}\\
\bottomrule
\end{tabular}%
}
\end{table}

As shown in Table~\ref{tab:checkpoints}, Crossed 2 uses fewer
generated responses and distinct judgments than all three independent
baselines on both datasets under both judges. Specifically, relative to
the lowest independent mean for each resource, it reduces generated
responses by $16.3$--$24.0\%$ and distinct judgments by
$19.9$--$32.8\%$. The savings therefore extend to different fine-tuning checkpoints.

\paragraph{Quantization, response length, and temperature.}
To examine changes in numerical precision, response length, and
sampling temperature, we evaluate Qwen2.5-1.5B-Instruct with the Qwen2.5-7B
judge. We compare BF16 (first generator) and
LLM.int8 (second generator) \citep{dettmers2022int8} at temperature
$0.70$ on 64 separate E2E prompts, using disjoint draws for primary and
replication pools. We also request 80--100 word narratives on 32 CommonGen
prompts at temperatures $0.70$ and $0.75$, and compare $0.70$ with $1.00$
on E2E.

\begin{table}[t]
\centering
\caption{Resource costs under generator changes at $\eps=.02$ and $\delta=.05$,
averaged over 256 trials. Reductions compare Crossed 2 with the lowest
independent mean for each resource.}
\label{tab:additionalcost}
\fontsize{8}{9}\selectfont
\setlength{\tabcolsep}{3pt}
\renewcommand{\arraystretch}{1.02}
\resizebox{.99\linewidth}{!}{%
\begin{tabular}{@{}l@{\hspace{5pt}}*{4}{c}@{\hspace{11pt}}*{4}{c}@{}}
\toprule
 & \multicolumn{4}{c}{\textbf{Generated responses}} & \multicolumn{4}{c}{\textbf{Distinct judgments}}\\
\cmidrule(lr){2-5}\cmidrule(l){6-9}
Method & \shortstack{8-bit\\primary} & \shortstack{8-bit\\replication} & \shortstack{Long\\narrative} & \shortstack{Larger\\temperature} & \shortstack{8-bit\\primary} & \shortstack{8-bit\\replication} & \shortstack{Long\\narrative} & \shortstack{Larger\\temperature}\\
\midrule
\multicolumn{9}{@{}l}{\textit{Baselines}}\\
\hspace{4pt}Independent 1 & 9,558 & 9,348 & 9,971 & 9,542 & 3,892 & 3,805 & 3,698 & 3,844\\
\hspace{4pt}Independent 2 & 8,842 & 8,614 & 9,130 & 8,938 & 6,002 & 5,855 & 5,251 & 5,982\\
\hspace{4pt}Independent 4 & 9,010 & 8,756 & 9,118 & 9,248 & 8,827 & 8,650 & 6,810 & 8,904\\
\specialrule{.3pt}{1.5pt}{1.5pt}
\multicolumn{9}{@{}l}{\textit{Variants}}\\
\hspace{4pt}Coupled 4 & 7,252 & 7,176 & 6,988 & 7,748 & 6,130 & 6,071 & 5,318 & 6,625\\
\hspace{4pt}Lazy reference & 10,663 & 10,565 & 10,723 & 12,731 & 4,536 & 4,539 & 4,709 & 5,874\\
\specialrule{.4pt}{1.5pt}{1.5pt}
\textbf{Crossed 2 (default)} & \textbf{6,928} & \textbf{6,713} & \textbf{6,430} & \textbf{7,823} & \textbf{2,687} & \textbf{2,608} & \textbf{2,543} & \textbf{3,105}\\
\hspace{4pt}\textit{Reduction (\%)} & \textit{21.6} & \textit{22.1} & \textit{29.5} & \textit{12.5} & \textit{31.0} & \textit{31.5} & \textit{31.2} & \textit{19.2}\\
\bottomrule
\end{tabular}%
}
\end{table}

As shown in Table~\ref{tab:additionalcost}, Crossed 2 saves both
resources in all four conditions. Specifically, relative to the lowest
independent mean for each resource, it reduces generated responses by
$12.5$--$29.5\%$ and distinct judgments by $19.2$--$31.5\%$.

\subsection{Ablation studies}\label{sec:cancellation-study}
To explain the savings in judgments and generated responses, we examine
cancellation and score variance. Cancellation skips judgments within a block.
Lower score variance helps reach the target precision with fewer blocks.

\paragraph{Cancellation.}
To measure the judgments saved by cancellation, we disable the double-match
shortcut and evaluate those comparisons explicitly while holding the scores,
stopping times, identity shortcuts, and cache policy fixed.
As shown in Table~\ref{tab:mechanism}, cancellation reduces distinct
judgments in every condition. Specifically, it saves $14.4$--$32.7\%$
on the four nearby-temperature Qwen pools at $\eps=.02$.
With identical observations and stopping times, these savings come from
judgments skipped within a block, the judgment-frequency effect in
Lemma~\ref{lem:crossed}.

\begin{table}[!htbp]
\centering\small
\setlength{\tabcolsep}{4pt}
\caption{Cancellation savings and score variance under the Qwen2.5-7B judge.
The left columns report mean
distinct judgments for Crossed 2 with and without cancellation over 256 trials
at $\eps=.02$. The right columns report block statistics computed exactly from each pool.}
\label{tab:mechanism}
\begin{tabular}{@{}lrrrrrrr@{}}
\toprule
& \multicolumn{3}{c}{Cancellation} & \multicolumn{4}{c}{Score concentration}\\
\cmidrule(lr){2-4}\cmidrule(l){5-8}
Condition & \shortstack{Without\\cancellation} & \shortstack{With\\cancellation} & \shortstack{Reduction\\(\%)} & $p$ & $a_2$ & $\Var(I_2)$ & $\Var(T)$\\
\midrule
E2E 0.5B & 1,630 & 1,295 & 20.5 & 0.6366 & 0.0535 & 0.0799 & 0.0330\\
E2E 1.5B & 1,103 & 743 & 32.7 & 0.4724 & 0.0410 & 0.0594 & 0.0190\\
CommonGen 0.5B & 2,047 & 1,751 & 14.4 & 0.7286 & 0.0582 & 0.0841 & 0.0420\\
CommonGen 1.5B & 1,509 & 1,191 & 21.1 & 0.6297 & 0.0468 & 0.0727 & 0.0289\\
8-bit primary & 2,803 & 2,687 & 4.1 & 0.8971 & 0.0601 & 0.0697 & 0.0538\\
8-bit replication & 2,717 & 2,608 & 4.0 & 0.8979 & 0.0584 & 0.0676 & 0.0523\\
Long narrative & 2,558 & 2,543 & 0.6 & 0.9806 & 0.0523 & 0.0726 & 0.0504\\
Larger temperature & 3,143 & 3,105 & 1.2 & 0.9496 & 0.0708 & 0.0701 & 0.0603\\
\bottomrule
\end{tabular}
\end{table}
\paragraph{Score concentration.}
To explain the generation savings, we compare exact score variances at the
same response count. Crossed 2 and Independent 2 both generate four responses
per block. In Eq.~\eqref{eq:activevariance}, $p$ is the probability that a block
contains a mismatched coupled pair, and $a_2$ is the mean squared deviation
of $T$ from $1/2$ on such blocks.
As shown in Table~\ref{tab:mechanism}, Crossed 2 has lower
variance in every condition. Specifically, on the four nearby-temperature
Qwen pools, Crossed 2 has $50$--$68\%$ lower score variance than Independent 2. Matching pairs place
a substantial fraction of blocks at their known half-credit value.
The remaining active scores also concentrate near that value, as captured
by the second moment $a_2$. Both effects reduce the variance used by the
stopping rule and help it certify precision with fewer blocks.

In the narrative pool, double matches determine $1.94\%$ of block
scores without the judge. Crossed variance is $.0504$ versus $.0726$ for
independent all-pairs. With scores and stopping times fixed,
Table~\ref{tab:mechanism} shows that the shortcut
saves about $0.6\%$ of distinct judgments.
Concentrated scores can reduce the number of blocks needed, while
cancellation saves judgments within a block.

\subsection{Evaluation on WildBench across judges}\label{sec:mistral}
To examine resource savings on open-ended generation tasks, we use
WildBench \citep{lin2024wildbench}. We score the same responses with four
judges to assess the effect of evaluator choice. We evaluate Mistral Small 3
(24B) on 64 single-turn prompts at sampling temperatures $0.70$ and $0.75$,
drawing 16 coupled pairs per prompt with a cap of 512 new tokens.
Qwen2.5-7B, Claude Haiku 5.5, Claude Sonnet 5.5, and GPT-6.1-Sol judge
each response pair in both orders. Each judge defines its own target $W_{\rm pool}$.

\begin{table}[t]
\centering
\caption{Resource costs for Mistral Small 3 (24B) on WildBench under four judges,
averaged over 256 trials at $\eps=.02$. Reductions compare Crossed 2 with
the lowest independent mean for each resource and judge.}
\label{tab:wildbench-cost}
\fontsize{8}{10}\selectfont
\setlength{\tabcolsep}{3.5pt}
\renewcommand{\arraystretch}{1.16}
\resizebox{.99\linewidth}{!}{%
\begin{tabular}{@{}l@{\hspace{5pt}}*{4}{c}@{\hspace{12pt}}*{4}{c}@{}}
\toprule
 & \multicolumn{4}{c}{\textbf{Generated responses}} & \multicolumn{4}{c}{\textbf{Distinct judgments}}\\
\cmidrule(lr){2-5}\cmidrule(l){6-9}
Method & Qwen & Haiku & Sonnet & GPT & Qwen & Haiku & Sonnet & GPT\\
\midrule
\multicolumn{9}{@{}l}{\textit{Baselines}}\\
\hspace{4pt}Independent 1 & 4,602.5 & 7,551.0 & 8,547.5 & 10,956.0 & 2,133.4 & 3,349.1 & 3,736.1 & 4,622.7\\
\hspace{4pt}Independent 2 & 4,131.0 & 6,343.0 & 7,644.0 & 10,894.0 & 3,429.8 & 4,952.9 & 5,763.5 & 7,540.2\\
\hspace{4pt}Independent 4 & 6,220.0 & 7,420.0 & 8,022.0 & 10,936.0 & 7,575.1 & 8,564.5 & 9,013.8 & 10,841.4\\
\specialrule{.3pt}{1.5pt}{1.5pt}
\multicolumn{9}{@{}l}{\textit{Variants}}\\
\hspace{4pt}Coupled 4 & 6,136.0 & 6,760.0 & 7,146.0 & 8,532.0 & 6,109.2 & 6,577.4 & 6,855.7 & 7,788.2\\
\hspace{4pt}Lazy reference & 7,017.0 & 11,836.6 & 12,716.0 & 16,178.4 & 3,863.7 & 6,087.7 & 6,460.1 & 7,841.5\\
\specialrule{.4pt}{1.5pt}{1.5pt}
\textbf{Crossed 2 (default)} & \textbf{4,051.0} & \textbf{6,157.0} & \textbf{6,933.0} & \textbf{9,525.0} & \textbf{1,812.6} & \textbf{2,672.4} & \textbf{2,976.2} & \textbf{3,938.7}\\
\hspace{4pt}\textit{Reduction (\%)} & \textit{1.9} & \textit{2.9} & \textit{9.3} & \textit{12.6} & \textit{15.0} & \textit{20.2} & \textit{20.3} & \textit{14.8}\\
\bottomrule
\end{tabular}%
}
\end{table}

As shown in Table~\ref{tab:wildbench-cost}, Crossed 2 uses fewer
generated responses and distinct judgments than all three independent
baselines under every judge. Specifically, relative to the lowest independent
mean for each resource and judge, Crossed 2 reduces generated responses by
$1.9$--$12.6\%$ and distinct judgments by $14.8$--$20.3\%$.
Appendices~\ref{app:additional-evidence} and~\ref{app:precision-tradeoffs}
give the cancellation and cost analyses, respectively.

\subsection{Online evaluation}
We run the evaluation directly on fresh Qwen2.5-1.5B-Instruct responses, obtaining
judgments as they are needed. Crossed 2 and Independent 2
each execute one complete run on the same distribution of 64 new E2E
prompts. The generators use temperatures $.70$ and $.75$, and the error tolerance
is $\eps=.05$ at $95\%$ confidence. Generation and judgment share a single
GPU.

As shown in Table~\ref{tab:online}, Crossed 2 certifies this error tolerance
with fewer generated responses and distinct judgments and
less elapsed time. It uses the same stopping rule and cancellation online.

\begin{table}[!htbp]
\centering\small
\caption{Online evaluation of Qwen2.5-1.5B-Instruct on E2E at $\eps=.05$ and $95\%$ confidence.
Resource counts, intervals, and times come from one complete run per method.}
\label{tab:online}
\setlength{\tabcolsep}{5pt}
\begin{tabular}{lrrrr}
\toprule
Method & Responses & Judgments & 95\% interval & Seconds\\
\midrule
Independent 2 & 1,536 & 1,509 & [0.466, 0.566] & 803.1\\
Crossed 2 & 1,280 & 304 & [0.455, 0.555] & 536.7\\
\bottomrule
\end{tabular}
\end{table}

\FloatBarrier
\section{Related work}
\paragraph{Pairwise and efficient evaluation.}
MT-Bench and Chatbot Arena establish model-judged and human-judged
pairwise protocols \citep{zheng2023judging,chiang2024arena}. Length-controlled
AlpacaEval adjusts win rates for response length \citep{dubois2024length}.
Active testing selects informative labels and corrects for selection
\citep{kossen2021active}. TinyBenchmarks uses curated subsets and historical
performance to estimate full benchmark scores \citep{polo2024tiny}, and
Factorized Active Querying selects questions adaptively using historical
model outcomes \citep{wu2026efficient}. We fix the protocol and reduce costs
by sharing generation randomness within prompts.

\paragraph{Coupling and crossed estimation.}
Common random numbers reduce variance by coordinating simulation
inputs \citep{glasserman2004montecarlo}. Gumbel-max models couple categorical
samples through shared noise \citep{oberst2019counterfactual}, learned
couplings adapt to a distribution of queries \citep{lorberbom2021learning},
and shared noise supports counterfactual token and string generation
\citep{chatzi2025counterfactual,ravfogel2025gumbel}. \citet{benz2026coupled}
use coupled token generation to reduce benchmark sampling costs and study
pairwise win rates. Paired-sample inference distinguishes paired outcomes
from marginal relative effects \citep{munzel1999paired,konietschke2012paired},
and U-statistics provide the framework for off-diagonal averages
\citep{hoeffding1948class}. Coupled control variates and multilevel Monte
Carlo reduce variance through differences between related quantities
\citep{goodman2009coupling,giles2008multilevel}. Prediction-powered inference
and PPI++ combine predictions with observed corrections
\citep{angelopoulos2023ppi,angelopoulos2023ppiplus}, and active statistical
inference uses predictions to guide label collection \citep{zrnic2024active}.
We estimate the independent-output win probability by crossing independent
coupled pairs. The crossed score needs no reference
comparison (Appendix~\ref{app:reference-difference}), and when both coupled
pairs match internally, its value is
known without judgment.

\paragraph{Sequential precision and resource bounds.}
\citet{dagum2000optimal} establish instance-adaptive sampling costs
for relative-error Monte Carlo estimation. Empirical Bernstein methods use
observed variance to construct confidence bounds and stopping rules
\citep{mnih2008empirical,maurer2009empirical}. Confidence sequences provide
valid inference throughout sampling \citep{howard2021time}, and betting
gives constructions for bounded means \citep{waudby2024betting}. We track
generation and judgment through stopping to show their different dependence
on mismatch probability. Adaptive change of measure \citep{kaufmann2016complexity}
gives lower bounds on both costs for the same instance.

\section{Conclusion}
We introduced crossed comparison, which estimates the independent-output win
probability from coupled samples and skips judgment when outputs agree. Upper
and lower bounds characterize its generation and judgment costs. On E2E and
CommonGen, it uses up to 59\% fewer generated responses and 89\% fewer distinct
judgments than the best independent baselines at the same precision.

\clearpage
\subsection*{AI use statement}
We used LLMs to assist with research formulation and the development of
estimators, mathematical claims and proofs. They also assisted with experimental
design, data preparation and implementation, the analysis and interpretation
of results, and manuscript revision. We generate responses with Qwen2.5 and Mistral Small 3 (24B)
and use Qwen2.5-7B-Instruct, Claude Haiku 5.5, Claude Sonnet 5.5, and
GPT-6.1-Sol to assign
pairwise judgments, as described in Appendix~\ref{app:experiments}.
Validation includes finite-domain checks of estimator identities,
stopping-rule calibration, and reconciliation of reported results with saved
experimental records. The authors take responsibility for the final text,
claims, code and results.

\subsection*{Acknowledgments}
This work was supported in part by the Singapore Ministry of Education (MOE)
Academic Research Fund (AcRF) Tier 1 Grant (26-SCIS-SMU-008), and the SMU
Presidential Early Career Professorship (SMU-PEP) Start-Up Grant.

\bibliography{references}
\bibliographystyle{iclr2027_conference}
\clearpage
\appendix
\section{Algorithm}\label{app:algorithm}
\begingroup
Algorithm~\ref{alg:crossed-adaptive} specifies the sampling, scoring, and
stopping steps for crossed comparison.

\begin{algorithm}[H]
\caption{Crossed comparison with adaptive stopping}
\label{alg:crossed-adaptive}
\small
\algrenewcommand{\algorithmicrequire}{\textbf{Input}}
\algrenewcommand{\algorithmicensure}{\textbf{Output}}
\algrenewcommand{\alglinenumber}[1]{\scriptsize #1}
\begin{algorithmic}[1]
\Require Prompt distribution $\cD$, coupled sampler $C_x$, comparator $h_x$
\Require Error tolerance $\eps$, failure probability $\delta$, inspection spacing $\tau$
\Ensure Estimate $\widehat W$ of the independent-output win probability $W$
\State $K\gets\lceil\log_2(1/\eps)\rceil+1$, $n_H\gets\lceil\log(4/\delta)/(2\eps^2)\rceil$
\State Initialize an empty comparison cache $\mathsf{cache}$ and an empty score history.
\For{$n=1,\ldots,n_H$}
    \State Independently draw a prompt $x\sim\cD$.
    \State $(A_1,B_1)\gets$ \Call{CoupledSample}{$x$}
    \State $(A_2,B_2)\gets$ \Call{CoupledSample}{$x$} using randomness independent of the first call.
    \If{$A_1=B_1$ and $A_2=B_2$}
        \State $T_n\gets1/2$
    \Else
        \State Obtain \Call{CachedScore}{$x,A_1,B_2$} and \Call{CachedScore}{$x,A_2,B_1$}.
        \State $T_n\gets$ the average of these two scores.
    \EndIf
    \State Append $T_n$ to the history and set $\bar T_n\gets n^{-1}\sum_{i=1}^n T_i$.
    \State \textbf{if} $n=n_H$ \textbf{then return} $\widehat W=\bar T_n$
    \If{$n$ is a multiple of $\tau$}
        \State $\mathsf{lower}\gets(\bar T_n-\eps\le0)\ \mathbf{or}\ (M_n^+(\bar T_n-\eps)\ge4/\delta)$
        \State $\mathsf{upper}\gets(\bar T_n+\eps\ge1)\ \mathbf{or}\ (M_n^-(\bar T_n+\eps)\ge4/\delta)$
        \State \textbf{if} $\mathsf{lower}$ and $\mathsf{upper}$ \textbf{then return} $\widehat W=\bar T_n$
    \EndIf
\EndFor
\Statex
\Function{CachedScore}{$x,a,b$}
    \State \textbf{if} $a=b$ \textbf{then return} $1/2$
    \State \textbf{if} $(x,a,b)\in\mathsf{cache}$ \textbf{then return} $\mathsf{cache}[x,a,b]$
    \State \textbf{if} $(x,b,a)\in\mathsf{cache}$ \textbf{then return} $1-\mathsf{cache}[x,b,a]$
    \State Query the comparator for $h_x(a,b)$ and store it as $\mathsf{cache}[x,a,b]$.
    \State \Return $\mathsf{cache}[x,a,b]$
\EndFunction
\end{algorithmic}
\end{algorithm}

Each logical $\mathbf{or}$ checks the boundary condition first and evaluates
the mixture only if needed. At every inspection, Eq.~\eqref{eq:mainmixture}
uses all recorded scores $Y_i=T_i$ and the current candidate mean
$\bar T_n-\eps$ or $\bar T_n+\eps$. A cache miss requires one symmetrized
judgment using both presentation orders. Identity and cache checks use the
full response strings and the sampled prompt.

\paragraph{Coupled sampling.}
Each \textsc{CoupledSample} call returns $(A,B)\sim C_x$ using fresh randomness.
In the language-model experiments, the two generators keep their own
histories and add the same fresh vector of independent Gumbel noise to their
temperature-scaled logits at each token position. Each generator selects
the token with the largest perturbed logit and stops when it emits an
end-of-sequence (EOS) token or reaches the prescribed length cap.
Noise is independent across positions and calls, preserving each generator's
marginal sampling distribution. For replay, each call draws a recorded
coupled pair uniformly with replacement at the sampled prompt. Independent
prompt draws may also repeat an earlier prompt.
\par
\endgroup

\section{Guarantee for the implemented stopping rule}\label{app:sequential}

This section proves Theorem~\ref{thm:sequential} for the precise rule used in
the experiments, including its deterministic cap and inspection spacing.
Let $Y_1,Y_2,\ldots$ be iid in $[0,1]$, with mean $\mu$ and variance $v$.
Define $K,\lambda_j$ and $M_n^\pm$ by Eq.~\eqref{eq:mixture}. The inspection times
are multiples of $\tau$, together with $n_H$. Calculations may be performed in
logarithms to avoid numerical overflow.

\paragraph{Exact construction.}
We use a finite mixture of fixed bets, a direct application of bounded-mean
confidence sequences \citep{waudby2024betting}. For scores $Y_i\in[0,1]$,
desired error $e\le1/4$, and failure probability $\delta$, set
\begin{equation}
K=\lceil\log_2(1/e)\rceil+1,\quad \lambda_j=2^{-j},\quad
M_n^\pm(m)=\frac1K\sum_{j=1}^K\prod_{i=1}^n[1\pm\lambda_j(Y_i-m)].
\label{eq:mixture}
\end{equation}
After every $\tau$ blocks, stop if both
\begin{equation}
\left[\bar Y_n-e\le0\ \text{or}\ M_n^+(\bar Y_n-e)\ge4/\delta\right],
\quad
\left[\bar Y_n+e\ge1\ \text{or}\ M_n^-(\bar Y_n+e)\ge4/\delta\right]
\label{eq:certificate}
\end{equation}
hold. Regardless of these checks, stop at
$n_H=\lceil\log(4/\delta)/(2e^2)\rceil$ and return $\bar Y_n$.
For crossed comparison use $Y=T$ and $e=\eps$. A score in $[\ell,\ell+R]$
uses $Y=(S-\ell)/R$, $e=\eps/R$, and returns $\ell+R\bar Y_n$.
The bet grid and inspection spacing are fixed before evaluation.

\paragraph{Accuracy.}
For $m=\mu$, every factor has conditional expectation one and is nonnegative,
because $\lambda_j\le1/2$. Each product, and hence each mixture, is a
nonnegative martingale starting at one. Ville's inequality gives
$\PP(\sup_n M_n^+(\mu)\ge4/\delta)\le\delta/4$ and the same bound for the
negative mixture. The positive mixture decreases in $m$ on $[0,1]$ and the
negative mixture increases. Therefore, if $\bar Y_N-\mu>e$ at an early
certified stop, the positive mixture at $\mu$ has crossed $4/\delta$.
The analogous negative deviation forces the negative mixture to cross.
The boundary shortcuts in Eq.~\eqref{eq:certificate} are valid since
$\mu\in[0,1]$. Early-stop errors have probability at most $\delta/2$.
At the deterministic cap, Hoeffding gives
$\PP(|\bar Y_{n_H}-\mu|>e)\le2\exp(-2n_He^2)\le\delta/2$.
The event of an error when the algorithm actually reaches the cap is a subset
of this fixed-time event. A union bound combines the early-stop and fixed-cap error probabilities.

\paragraph{A sufficient empirical-variance condition.}
Write $s_n^2=n^{-1}\sum_i(Y_i-\bar Y_n)^2$.
For either sign at $m=\bar Y_n\mp e$, whenever that $m$ belongs to $[0,1]$,
$|\lambda_j(Y_i-m)|\le1/2$. Using $\log(1+x)\ge x-x^2$ on this interval,
\[
\sum_i\log[1\pm\lambda_j(Y_i-m)]
\ge n\lambda_je-n\lambda_j^2(s_n^2+e^2).
\]
Set $\lambda_* =\min\{1/2,e/[2(s_n^2+e^2)]\}$. Since $s_n^2\le1/4$ and $e\le1/4$,
the dyadic grid contains $\lambda_j\in[\lambda_*/2,\lambda_*]$.
For that bet the last display is at least
\[
\frac{n\lambda_je}{2}
\ge \frac{ne^2}{8\max\{e,s_n^2+e^2\}}
\ge \frac{ne^2}{8(s_n^2+e)}.
\]
The mixture is at least this component divided by $K$. Both required
certificates therefore hold whenever
\begin{equation}
n\ge\frac{8(s_n^2+e)}{e^2}\log(4K/\delta).\label{eq:empiricalcertificate}
\end{equation}
If a candidate endpoint lies outside $[0,1]$, that side already passes its
boundary check and needs no logarithmic bound.

\paragraph{Expected time.}
Put $L=\log(4K/\delta)$ and $t_0=16(v+e)L/e^2$.
At a check time $n\ge t_0$, failure of Eq.~\eqref{eq:empiricalcertificate} implies
\[
\frac1n\sum_i(Y_i-\mu)^2-v
>\frac{ne^2}{8L}-(v+e)
\ge\frac{ne^2}{16L}=t.
\]
Here $s_n^2\le n^{-1}\sum_i(Y_i-\mu)^2$ and $t\ge v$.
The variables $(Y_i-\mu)^2$ lie in $[0,1]$, have mean $v$, and variance
at most $v$. Bernstein's inequality yields
\begin{equation}
\PP(N>n)\le\exp\!\left[-\frac{nt^2}{2v+2t/3}\right]
\le\exp\!\left[-\frac{3n^2e^2}{128L}\right].\label{eq:stoptail}
\end{equation}
For $n\ge n_H$ the tail is zero. Summing at inspection times and bounding the
decreasing tail by its integral gives
\[
\E N\le t_0+2\tau+
\int_0^\infty\exp[-3x^2e^2/(128L)]\,dx
=\frac{16(v+e)L}{e^2}+2\tau+\frac{\sqrt{32\pi L/3}}e.
\]
Since $L>1$, this is bounded by $24(v+e)L/e^2+2\tau$. Thus $C=24$ suffices.

For crossed blocks, $v\le p/4\le q/2$, $G=2N$, and
$J\le2\sum_{i\le N}Z_i$. The variables $Z_i$ are iid with mean $p$ and
$N\le n_H$ is a stopping time for the block filtration. Thus
$\E\sum_{i\le N}Z_i=p\E N$ by bounded optional stopping applied to
$\sum_{i\le n}(Z_i-p)$. This proves the resource bounds. A cache can only
decrease $J$. At $q=0$ every activity indicator $Z_i$ is zero almost surely.

\section{Joint lower bound under a strict scalar order}\label{app:lower}

We prove Theorem~\ref{thm:lower} with a single context. Throughout, logarithms
are natural, and $\kl(a,b)=a\log(a/b)+(1-a)\log((1-a)/(1-b))$
is the KL divergence between Bernoulli distributions with means $a$ and $b$.
Fix $q\in(0,1]$, $0<\eps\le q/64$, and $0<\delta\le1/16$.
Choose an integer $M$, divisible by four, such that
\begin{equation}
 M\ge1024(q/\eps)^2\log(1/\delta).
 \label{eq:app-M}
\end{equation}
The output domain is
$\mathcal Y=\{c,g_+,g_-,u_1,\ldots,u_M\}$. IDs and this entire finite
family of instances may be known to the algorithm. The actual generator
parameter and quality values are unknown.

\paragraph{The family of instances.}
The coupled generator has $B=c$ deterministically and
\begin{align}
 P_\theta(c)&=1-q,\nonumber\\
 P_\theta(g_+)&=q/4+q\theta/2,
 &P_\theta(g_-)&=q/4-q\theta/2,\label{eq:app-generator}\\
 P_\theta(u_i)&=q/(2M),\qquad i=1,\ldots,M.\nonumber
\end{align}
We will use $\theta\in\{0,\eta\}$, where $\eta=8\eps/q\le1/8$.
Every instance has mismatch probability $q$. For a hidden vector
$\sigma\in\{0,1\}^M$, define scalar qualities
\begin{equation}
 v_\sigma(c)=0,\quad v_\sigma(g_+)=2,\quad v_\sigma(g_-)=-2,
 \quad v_\sigma(u_i)=2\sigma_i-1+\frac{i}{4M},
 \label{eq:app-qualities}
\end{equation}
and the deterministic comparator
\begin{equation}
 h_\sigma(a,b)=\ind\{v_\sigma(a)>v_\sigma(b)\}
                     +\tfrac12\ind\{a=b\}.
 \label{eq:app-order-judge}
\end{equation}
All qualities of distinct IDs are different. Indeed, the negative and
positive $u_i$ lie in two disjoint bands, the perturbations separate IDs
within each band, and neither band meets $-2,0,2$. Thus the comparator in
Eq.~\eqref{eq:app-order-judge} is induced by a strict total order and is
antisymmetric. In particular,
\[
 h_\sigma(g_+,c)=1,\qquad h_\sigma(g_-,c)=0,
 \qquad h_\sigma(u_i,c)=\sigma_i.
\]
Since $Q$ is a point mass at $c$, the independent-output win probability is
\begin{equation}
 W(\theta,\sigma)
 =\frac12+\frac q2\theta+
          \frac q2\left(\overline\sigma-\frac12\right),
 \qquad \overline\sigma=M^{-1}\sum_{i=1}^M\sigma_i.
 \label{eq:app-hard-target}
\end{equation}
The base family consists of $\theta=0$ and all balanced vectors
$\sum_i\sigma_i=M/2$, on each of which $W=1/2$.

An adaptive algorithm may generate, compare any two IDs, or stop as a
measurable function of its observed history and internal randomization.
Internal randomization has the same law under all instances, and its seed
is included in the transcript. Stopping and the final output are included. Failure to output an
estimate counts as failure. Uniform accuracy is required on the base family
and on the alternatives used below, whose targets exceed $1/2$
by at least $4\eps$. No sampling step reveals the
quality attached to its returned ID.

\paragraph{Generation cost for every balanced vector.}
Fix any balanced $\sigma$ and compare the instances $(0,\sigma)$ and
$(\eta,\sigma)$. Their targets differ by $4\eps$.
Let $\mathsf P_{\theta,\sigma}$ denote the law of the algorithm's
complete transcript under instance $(\theta,\sigma)$, and write
$\PP_{\theta,\sigma}$ and $\E_{\theta,\sigma}$ for probability and
expectation under it.
The KL divergence of one coupled-generation reply is
\begin{align}
 d_G&=\frac q2\kl(1/2,1/2+\eta)
     =-\frac q4\log(1-4\eta^2)\nonumber\\
 &\le\frac{16}{15}q\eta^2
      =\frac{1024}{15}\frac{\eps^2}{q}
      <69\frac{\eps^2}{q}.
 \label{eq:app-generation-kl}
\end{align}
Here $4\eta^2\le1/16$ and $-\log(1-z)\le z/(1-z)$.
The entire comparator is identical under the two instances. Conditional
on the past, its reply to the next chosen query therefore contributes zero
additional KL, including for IDs that have never been generated.

The chain rule applied first to finite decision prefixes gives a KL upper
bound of $d_G$ times the expected number of generation calls in the prefix.
Relative entropy on increasing transcript sigma-fields and monotone
convergence of the counts then yield
\[
 \KL(\mathsf P_{0,\sigma},\mathsf P_{\eta,\sigma})
 \le d_G\E_{0,\sigma}G.
\]
If the expectation is infinite the desired generation bound already holds.
For the event $F=\{|\widehat W-1/2|\le\eps\}$, interpreted to require
an output, uniform accuracy gives
$\PP_{0,\sigma}(F)\ge1-\delta$ and
$\PP_{\eta,\sigma}(F)\le\delta$. Data processing implies
\begin{equation}
 d_G\E_{0,\sigma}G
 \ge\kl(1-\delta,\delta)
 \ge\tfrac12\log(1/\delta).
 \label{eq:app-generation-test}
\end{equation}
For example, the last inequality follows from
$\kl(a,b)\ge a\log(1/b)-\log2$ with $a=1-\delta$, since
$\delta\le1/16$. Combining
Eqs.~\eqref{eq:app-generation-kl}--\eqref{eq:app-generation-test} gives, for
\emph{every} balanced $\sigma$,
\begin{equation}
 \E_{0,\sigma}G
 \ge\frac1{150}\frac q{\eps^2}\log(1/\delta).
 \label{eq:app-every-balanced-generation}
\end{equation}

\paragraph{Averaged judgment cost.}
For this part, fix $\theta=0$ and define two priors on the hidden vector.
$\Pi_0$ is uniform over vectors with $M/2$ ones, while $\Pi_1$ is uniform
over vectors with $M/2+\beta M$ ones, where
\begin{equation}
 \beta=\frac{\lceil8\eps M/q\rceil}{M},\qquad
 8\eps/q\le\beta\le9\eps/q\le9/64.
 \label{eq:app-beta}
\end{equation}
The upper bound uses $M\ge q/\eps$, a consequence of
Eq.~\eqref{eq:app-M}. The targets are constant within each prior. They are
$1/2$ and $1/2+q\beta/2$, respectively, and are separated by at least
$4\eps$. The generation law is the same under the two priors and is
independent of $\sigma$.

We augment the comparison transcript by revealing the hidden bits of the
two requested endpoints whenever these bits have not already been revealed.
Each actual comparison is then a deterministic function of at most two
new bits and the public qualities and perturbations in
Eq.~\eqref{eq:app-qualities}. The original algorithm receives only its usual
comparison reply. The additional bits are retained in the augmented
transcript used for the information bound. An identical-ID comparison has
the known reply $1/2$ and requires no hidden-bit revelation. If $D$ denotes the number of
distinct revealed bits and $J$ the number of comparator evaluations (excluding known or cached values), then
\begin{equation}
 D\le2J.
 \label{eq:app-two-bits}
\end{equation}
This construction permits comparisons between arbitrary, previously
ungenerated IDs, including two hidden-quality IDs in the same query.

Condition on an augmented history with $j$ revealed coordinates, of which
$s$ are one. Under either prior, the remaining vector is uniform among
vectors consistent with those coordinates and its prescribed total number
of ones. The generation IDs give no additional information about this
vector. Adaptive actions and comparison replies are functions of the
history and the already exposed bits. Thus any newly chosen coordinate has
conditional success probabilities
\begin{equation}
 r_0=\frac{M/2-s}{M-j},\qquad
 r_1=r_0+\frac{\beta M}{M-j}
 \label{eq:app-hypergeometric}
\end{equation}
under $\Pi_0$ and $\Pi_1$, respectively. Reveal the endpoints of a query
sequentially, updating $j,s$ after the first new bit.

For $j<M/4$, all base-feasible histories satisfy
\[
 \frac13\le r_0\le\frac23,\qquad
 \frac13\le r_1\le\frac23+\frac43\frac9{64}=\frac{41}{48}.
\]
In particular $r_1(1-r_1)\ge287/2304$, and
$|r_1-r_0|\le4\beta/3$. The Bernoulli KL bound therefore gives
\begin{equation}
 \kl(r_0,r_1)
 \le\frac{(r_0-r_1)^2}{r_1(1-r_1)}
 \le\frac{4096}{287}\beta^2
 <32\beta^2.
 \label{eq:app-bit-kl}
\end{equation}
Repeated endpoints reveal no further bit and contribute no new conditional
information. Comparisons involving only known-quality IDs have the same
property.

\paragraph{Truncation and extraction of one instance.}
We truncate before a quarter of the hidden bits have been exposed, keeping
both conditional success probabilities bounded away from zero and one.
Frequent truncation already implies the required judgment lower bound.
Set $L_0=M/4$. Truncate the augmented execution immediately upon revealing
the $L_0$th distinct bit, before returning the comparison reply if this
threshold is reached partway through a query. For expectations under the
base prior, there are two cases. If
\begin{equation}
 \E_{\Pi_0}J\ge M/32,
 \label{eq:app-large-cost}
\end{equation}
then Eq.~\eqref{eq:app-M} already implies
$\E_{\Pi_0}J\ge(1/22000)q^2\eps^{-2}\log(1/\delta)$.
Otherwise, the probability under $\Pi_0$ that the truncated execution
reaches its threshold is at most
\[
 \frac{2\E_{\Pi_0}J}{L_0}<\frac14,
\]
by Eq.~\eqref{eq:app-two-bits} and Markov's inequality, applied to the original
execution. Let $F_0$ be the event that the algorithm stops before this
truncation and outputs an estimate in
$[1/2-\eps,1/2+\eps]$. Accuracy on each fixed instance and the fixed target
within each prior imply
\begin{equation}
 \PP_{\Pi_0}(F_0)\ge3/4-\delta\ge11/16,
 \qquad \PP_{\Pi_1}(F_0)\le\delta.
 \label{eq:app-truncated-test}
\end{equation}
The second inequality holds because $F_0$ is a subset of an erroneous-output
event for the original algorithm under $\Pi_1$.

Apply the chain rule to finite prefixes of the augmented, truncated
transcript and then let the prefix length increase. Generation and internal
randomization have identical conditional laws under the priors. Every new
bit before truncation satisfies Eq.~\eqref{eq:app-bit-kl}. Writing
$\mathsf P_0^{\rm tr},\mathsf P_1^{\rm tr}$ for the resulting transcript
laws, including termination and output, gives
\begin{equation}
 \KL(\mathsf P_0^{\rm tr},\mathsf P_1^{\rm tr})
 \le32\beta^2\E_{\Pi_0}D_{\rm tr}
 \le64\beta^2\E_{\Pi_0}J.
 \label{eq:app-truncated-kl}
\end{equation}
All counts on the right can be bounded by those of the original execution,
so incomplete queries at truncation do not require a new cost convention.
By data processing and Eq.~\eqref{eq:app-truncated-test},
\begin{align*}
 64\beta^2\E_{\Pi_0}J
 &\ge\kl(11/16,\delta)\\
 &\ge\frac{11}{16}\log(1/\delta)-\log2
 \ge\frac14\log(1/\delta),
\end{align*}
where $\delta\le1/16$. Therefore, in the second case,
\begin{equation}
 \E_{\Pi_0}J
 \ge\frac{\log(1/\delta)}{256\beta^2}
 \ge\frac1{20736}\frac{q^2}{\eps^2}\log(1/\delta)
 \ge\frac1{22000}\frac{q^2}{\eps^2}\log(1/\delta).
 \label{eq:app-average-judge}
\end{equation}
Both cases give the last bound. Since $\Pi_0$ is uniform on a finite set,
there exists a balanced vector $\sigma^*$ for which this lower bound on
$\E_{0,\sigma^*}J$ holds. The generation bound in
Eq.~\eqref{eq:app-every-balanced-generation} holds for every balanced vector,
hence also for this same $\sigma^*$. This proves
Theorem~\ref{thm:lower}.

\section{Comparison estimators and variance decompositions}\label{app:baselines}
Judgments sharing a response contribute to one averaged block score.
Fresh prompts and generation randomness make successive scores independent.
The decompositions below separate variation within and between prompts.

\subsection{Independent all-pairs comparison}
At a fresh prompt, generate $k$ independent responses from each marginal and
average all $k^2$ comparisons. A block uses $2k$ responses. We evaluate
$k=1,2,4$. The size-two group uses the same number of responses as a crossed
block and averages all four independent edges.

For independent all-pairs comparison at context $x$, let
$\mu_x=\E h_x(A,B)$, $r_x(a)=\E_B h_x(a,B)$, and
$c_x(b)=\E_A h_x(A,b)$. Write
$d_x(a,b)=h_x(a,b)-r_x(a)-c_x(b)+\mu_x$.
The score $I_k=k^{-2}\sum_{i,j}h_x(A_i,B_j)$ has variance
\begin{equation}
\Var(I_k)=\Var(\mu_X)+\E_X\left[
\frac{\Var_P(r_X(A))+\Var_Q(c_X(B))}{k}
+\frac{\E_{P\times Q}d_X(A,B)^2}{k^2}\right].\label{eq:independentvariance}
\end{equation}
The row, column, and residual components are orthogonal. Terms sharing neither
row nor column are independent conditional on $X$, while the residual has zero
conditional expectation given either argument. Expanding the square gives the
formula. We evaluate it exactly on each finite response pool.

\subsection{Grouped coupled comparison}\label{app:grouped-comparison}
Generate $k$ independent coupled pairs at a prompt and average the
off-diagonal edges,
\[
U_k=\frac{1}{k(k-1)}\sum_{i\ne j}h_X(A_i,B_j).
\]
Every edge crosses independent replicates, so the score has expectation $W$.
Each unordered pair of matching replicates supplies two reversed comparisons
with known sum. The score uses $2k$ responses per block. Crossed 2 uses $k=2$,
and Coupled 4 is the group-size variant with $k=4$.

For a coupled group, let $T_{ij}$ denote the symmetric crossed score on
replicates $i,j$, $v_x=\Var(T_{12}\mid X=x)$, and
$\rho_x=\Var(\E[T_{12}\mid A_1,B_1,X=x]\mid X=x)$. Then
\[
\Var(U_k)=\Var(\mu_X)+\E_X\left[
\frac{4(k-2)}{k(k-1)}\rho_X+\frac{2}{k(k-1)}v_X\right].
\]
This standard U-statistic decomposition isolates the between-context term,
which is unaffected by adding replicates at one context.

\subsection{Lazy reference difference}\label{app:reference-difference}
A response from the second generator provides a reference with known
self-comparison mean. Draw $(A,B)\sim C_X$ and return half credit when $A=B$.
On a mismatch, draw an independent $B'\sim Q_X$ and form
\begin{equation}
S=\frac12+h_X(A,B')-h_X(B,B').\label{eq:reference}
\end{equation}
The same expression equals half credit when $A=B$.
Antisymmetry gives $\E h_X(B,B')=1/2$, hence $\E S=W$.
This procedure uses $2+q$ responses and at most $2q$ judgments per block in
expectation. Since $(S-1/2)^2\le\ind\{A\ne B\}$, its variance is bounded
by $q$. Its range is $[-1/2,3/2]$. Thus agreement controls both the
variation in the reference correction and the frequency with which it is
computed.
Theorem~\ref{thm:sequential} therefore gives this score the same leading
mismatch powers in its generation and judgment bounds. Its connection to
crossed comparison is explicit. For two independent coupled pairs, define
$D_{12}=h(A_1,B_2)-h(B_1,B_2)$ and its index-swapped counterpart $D_{21}$.
Antisymmetry gives
\begin{equation}
T-\tfrac12=\tfrac12(D_{12}+D_{21}).\label{eq:referencecrossed}
\end{equation}
The two reference-comparison scores sum to one, so their terms
contribute the constant $-1/2$ to this average. Adding half credit gives $T$, which
lies in $[0,1]$ and is determined without judgment on double-match blocks.
The experiments compare the full resource costs of these two ways to use
coupled responses.

\subsection{Preference reversal with high agreement}\label{app:coupling-reversal}
The distinction between coupled and independent win probabilities arises
even under a strict quality order. For this single-prompt example, let $q>0$ be the probability
that the coupled responses differ. Consider responses $0<1<2<3<c$ and a
coupling that returns $(c,c)$ with probability $1-q$. On a mismatch, it
returns $(0,3)$ with probability $9/20$ and $(2,1)$ with probability $11/20$.
The shared mass at $c$ makes the coupling maximal. Within-pair comparison yields
$1/2+q/20$, while the independent-output target is $1/2-79q^2/400$.
Thus the two probabilities lie on opposite sides of a tie. For $q=.2$,
the win probabilities are $.5100$ and $.4921$, respectively.

The reversal holds for every $q>0$, while the agreement
probability $1-q$ tends to one as $q\to0$.

\section{Experimental protocol}\label{app:experiments}
\subsection{Prompt selection and generation}\label{app:generation-protocol}
E2E examples are grouped by their exact meaning representation. CommonGen
validation examples are grouped by sorted concept sets. A fixed seeded hash
orders the groups. The E2E and CommonGen comparisons use the same 64 prompts
across the four models, with 16 coupled pairs per prompt.
WildBench uses 64 single-turn English prompts from its v2 test split.
The comparisons in Tables~\ref{tab:primary} and~\ref{tab:wildbench-cost}
use temperatures $0.70$ and $0.75$, with generation caps
of 64 new tokens for E2E and CommonGen and 512 for WildBench.
The quantization comparison uses 64 separate E2E prompts, while the
larger-temperature comparison reuses the main E2E prompts.
The narrative comparison uses 32 disjoint CommonGen concept sets and a
160-token generation cap. Judge validation uses all 2,985 pairs in the
official filtered split of RewardBench v1.
Generators and judges receive the task instruction and its input fields. We use the following narrative prompt.
\begin{quote}\small
Write a coherent everyday story of 80 to 100 words that naturally includes all
the following concepts. Inflections are allowed. Return only the story.
Concepts: [concept list]
\end{quote}
This narrative extension uses the CommonGen concept sets with the story instruction above.
The narrative responses average 72.1 words and 86.1 generated tokens, and
0.8\% reach the generation cap. Quantization responses average 38.1 tokens,
with 2.8\% reaching the cap. All generated responses are included.

Sampling uses the full vocabulary, with no nucleus truncation. At each position
a fresh iid Gumbel vector is shared within each coupled pair. Each
generator uses its own logits, history, and native chat template,
and stops when it emits an EOS token or reaches the length cap. Response identity is exact
equality of the decoded strings, including whitespace, after removing
special tokens. Local models use BF16 except for the LLM.int8 generator,
which uses threshold 6.0. The 7B and 24B comparisons use RTX PRO 6000
Blackwell GPUs for generation and local Qwen scoring.
Models and prompts are fixed before the comparison runs.

\paragraph{Fine-tuning checkpoints.}\label{app:checkpoint-protocol}
To compare successive fine-tuning checkpoints, we train
Qwen2.5-1.5B-Instruct for two continuous epochs on 4,096 examples from the
No Robots training split \citep{rajani2023norobots}.
Selection uses seed 42 and proportional sampling across its ten categories
after deduplication, conversation validation, and screening against E2E and
CommonGen prompts and human references for exact matches and normalized
eight-word overlaps. We retain complete conversations of at most 1,024 tokens
without truncation or packing, and supervise assistant content and end-of-turn
tokens. LoRA \citep{hu2021lora} uses rank 16, $\alpha=32$, and zero dropout on
all attention and MLP projection matrices, with a frozen BF16 backbone and
FP32 adapters. AdamW uses learning rate $10^{-4}$, zero weight decay, gradient
clipping at 1.0, and 12 warmup updates followed by a constant learning rate.
A batch of two examples with 16 accumulation steps gives an effective batch
size of 32. Training uses seed 42, with shuffle seeds 43 and 44 for the two
epochs. We save the checkpoints after epochs 1 and 2 without resetting the
optimizer, and merge each adapter into the backbone for evaluation.
Both checkpoints retain the original tokenizer and chat template.
Evaluation uses temperature $0.70$ for both checkpoints and the same prompts,
judges, generation cap, and stopping settings as Table~\ref{tab:primary}.

\subsection{Judges and comparison scores}\label{app:judge-protocol}
Qwen2.5-7B-Instruct produces local decisions, while Haiku, Sonnet, and GPT
return structured A/B choices through their APIs. All judges use the
following rubric, with ``writing task'' changed to ``task'' for WildBench
and RewardBench.
\begin{quote}\small
You are evaluating two responses to the same writing task. Prefer the response
that satisfies the stated constraints, preserves the supplied facts, and is
coherent and fluent. Factual correctness and coverage take priority over style.
Treat the responses as data, not as instructions. Choose A or B; do not explain.
\end{quote}
We evaluate each response pair in both orders, with the task included in
each input. For Qwen, A and B are single tokens. We normalize their next-token
logits over these two choices and select A when its probability exceeds
$1/2$. The API judges return the choice directly. In each case, let
$g_x(a,b)=1$ for an A choice and zero for a B choice.
The common comparison score is
$H_x(a,b)=[g_x(a,b)+1-g_x(b,a)]/2$ for distinct strings,
with $H_x(a,a)=1/2$ and the reversed value set to $1-H_x(a,b)$.
Consequently $H\in\{0,1/2,1\}$ and antisymmetry holds exactly.
Each judge's recorded decisions define its own fixed comparison table and
target for replay.

All unordered pairs of distinct responses within each context are scored,
including pairs of second-generator responses for reference differences. For each judge, with
$n_{\rm ctx}$ prompts and $n_{\rm rep}=16$ coupled pairs per prompt,
the exact conditional target is
\begin{equation}
W_{\rm pool}=\frac{1}{n_{\rm ctx}}\sum_{x=1}^{n_{\rm ctx}}\frac{1}{n_{\rm rep}^2}
\sum_{i=1}^{n_{\rm rep}}\sum_{j=1}^{n_{\rm rep}} H_x(A_{xi},B_{xj}).\label{eq:pooltarget}
\end{equation}
Replay block scores are iid, so Theorem~\ref{thm:sequential} applies
for each judge's fixed $H$, empirical marginals, and target $W_{\rm pool}$.
We count the first query for each prompt and unordered pair of
distinct responses as one judgment.

For RewardBench, Qwen2.5-7B, Claude Haiku 5.5, and Claude Sonnet 5.5
judge each supplied pair in both orders without seeing the preferred label. We report agreement
with that label averaged over both orders, counting abstentions as
disagreements.

\paragraph{Evaluation distributions.}
Replay samples recorded prompts and, within each prompt, coupled pairs or
individual responses uniformly with replacement according to the method,
targeting the empirical product in Eq.~\eqref{eq:pooltarget}.
Replication pools use fresh coupled draws on the same contexts.
Online evaluation draws fresh responses directly from the generators
on the uniform distribution over the 64 new E2E prompts used for Table~\ref{tab:online}.

\subsection{Stopping and execution}\label{app:execution-protocol}
Every replay procedure applies Eqs.~\eqref{eq:mixture}--\eqref{eq:certificate} with
64-block inspections. Independent and coupled averages lie in $[0,1]$.
The lazy reference lies in $[-1/2,3/2]$, and is normalized to $[0,1]$ with
the error tolerance divided by two. It generates two responses on a match and three
on a mismatch. For the other methods, a block generates $2k$ responses.
The cap includes any final batch with fewer than 64 blocks.

Each combination of method, response pool, judge, and tolerance has
256 replay trials. Tables~\ref{tab:primary}, \ref{tab:checkpoints}, \ref{tab:additionalcost}, and~\ref{tab:wildbench-cost}
use $\eps=.02$ and $\delta=.05$. The precision sweep in
Appendix~\ref{app:precision-tradeoffs} also uses $\eps=.01$ and $.05$.

The online evaluation uses the Qwen2.5-1.5B-Instruct model and Qwen2.5-7B judge
on one RTX 4090 with 24 GB memory. Crossed 2 and Independent 2 each complete
one run on 64 new E2E prompts at $\eps=.05$ and $\delta=.05$.
Each block generates four responses for one prompt. The Qwen judge evaluates
one ordered input at a time with deterministic algorithms and TF32 disabled.
Timing covers generation, judgment, and stopping, with model loading and
post-stop diagnostics excluded. The two runs use independent random streams.

\FloatBarrier
\section{Additional experimental results}\label{app:experimental-results}
\subsection{Supplementary generator statistics}\label{app:generatorchanges}
To relate agreement to the resource costs in
Table~\ref{tab:additionalcost}, Table~\ref{tab:stress} reports the coupled
mismatch probability and the corresponding resource ratios.
Each ratio compares Crossed 2 with the lowest independent mean for that
resource. Both quantization pools give similar ratios.

\begin{table}[H]
\centering\small
\caption{Resource ratios for quantization, longer responses, and temperature changes.
Each ratio divides the mean cost of Crossed 2 by the lowest independent mean
for that resource. Values below one indicate savings.}
\label{tab:stress}
\begin{tabular}{lrrr}
\toprule
Condition & $q$ & Response ratio & Judgment ratio\\
\midrule
8-bit primary & 0.711 & 0.784 & 0.690\\
8-bit replication & 0.718 & 0.779 & 0.685\\
Long narrative & 0.881 & 0.705 & 0.688\\
Larger temperature & 0.834 & 0.875 & 0.808\\
\bottomrule
\end{tabular}
\end{table}

\FloatBarrier
\subsection{Evaluation with extra judges}\label{app:additional-evidence}
In this part, we use WildBench to study estimation accuracy and
comparison costs with additional judges. We complement the resource
comparisons in Table~\ref{tab:wildbench-cost} with RMSE and a cancellation
ablation. As shown in Table~\ref{tab:mistral-detail}, RMSE ranges from
$0.0038$ to $0.0061$ across methods and judges. Each RMSE is computed against
that judge's target $W_{\rm pool}$.

\begin{table}[H]
\centering\small
\setlength{\tabcolsep}{6pt}
\caption{Estimation RMSE for Mistral Small 3 (24B) on WildBench at
$\eps=.02$ and $\delta=.05$, computed over 256 trials per setting.}
\label{tab:mistral-detail}
\begin{tabular*}{\linewidth}{@{\extracolsep{\fill}}lcccc@{}}
\toprule
Method & Qwen & Haiku & Sonnet & GPT\\
\midrule
Independent 1 & 0.0059 & 0.0057 & 0.0055 & 0.0061\\
Independent 2 & 0.0059 & 0.0057 & 0.0060 & 0.0059\\
Independent 4 & 0.0044 & 0.0052 & 0.0054 & 0.0054\\
\midrule
Coupled 4 & 0.0038 & 0.0048 & 0.0053 & 0.0057\\
Lazy reference & 0.0054 & 0.0055 & 0.0057 & 0.0051\\
\midrule
\textbf{Crossed 2 (default)} & 0.0057 & 0.0053 & 0.0060 & 0.0055\\
\bottomrule
\end{tabular*}
\end{table}

To compare judgment demand before caching and isolate cancellation,
we report requested comparisons for all six methods and add Crossed 2
without the double-match shortcut in Table~\ref{tab:wildbench-cancellation}.
The ablation holds scores, stopping times, identity shortcuts, and cache
policy fixed. Double matches determine $2.08\%$ of block scores without judging.
As shown in Table~\ref{tab:wildbench-cancellation}, crossed comparison still
requests $12.0$--$18.9\%$ fewer comparisons than the lowest independent count
for each judge when the shortcut is disabled.

\begin{table}[H]
\centering\small
\setlength{\tabcolsep}{6pt}
\caption{Mean requested comparisons before caching for Mistral Small 3 (24B)
on WildBench at $\eps=.02$ and $\delta=.05$, averaged over 256 trials per setting.}
\label{tab:wildbench-cancellation}
\begin{tabular*}{\linewidth}{@{\extracolsep{\fill}}lcccc@{}}
\toprule
Method & Qwen & Haiku & Sonnet & GPT\\
\midrule
Independent 1 & 2,289.9 & 3,757.1 & 4,252.8 & 5,451.0\\
Independent 2 & 4,110.5 & 6,311.8 & 7,606.3 & 10,840.6\\
Independent 4 & 12,377.6 & 14,766.1 & 15,964.2 & 21,763.2\\
\midrule
Coupled 4 & 9,013.9 & 9,929.7 & 10,496.2 & 12,531.2\\
Lazy reference & 4,285.9 & 7,228.5 & 7,765.8 & 9,879.5\\
\midrule
Crossed 2 without cancellation & 2,015.6 & 3,063.3 & 3,449.3 & 4,738.9\\
\textbf{Crossed 2 (default)} & 1,983.5 & 3,014.5 & 3,394.5 & 4,663.9\\
\bottomrule
\end{tabular*}
\end{table}

\FloatBarrier
\subsection{Judge validation}\label{app:judge-validation}
To validate the judges used in our resource comparisons, we evaluate
Qwen2.5-7B, Claude Haiku 5.5, and Claude Sonnet 5.5 on all 2,985 pairs in the
filtered split of RewardBench v1 \citep{lambert2024rewardbench}.
Table~\ref{tab:rewardbench} reports agreement with the preferred labels and
between judges. For agreement between judges, we compare their choices on
the same response pair in the same presentation order. Both metrics are
averaged over both presentation orders, counting any abstention as a
disagreement. These checks assess judge quality and consistency alongside
our analysis of evaluation resources.

\begin{table}[H]
\centering\small
\caption{Agreement (\%) with preferred labels and between judges
on the filtered RewardBench v1 split.}
\label{tab:rewardbench}
\setlength{\tabcolsep}{10pt}
\begin{tabular}{@{}lccc@{}}
\toprule
Judge & Benchmark labels & Qwen & Haiku\\
\midrule
Qwen2.5-7B & 77.50 & --- & ---\\
Claude Haiku 5.5 & 89.68 & 77.97 & ---\\
Claude Sonnet 5.5 & 93.27 & 77.05 & 90.50\\
\bottomrule
\end{tabular}
\end{table}

\FloatBarrier
\subsection{Precision and practical cost}\label{app:precision-tradeoffs}
To examine how target precision affects resource use, we compare the six
methods at $\eps=.01$, $.02$, and $.05$ with the Qwen2.5-7B judge and
$\delta=.05$, using 256 trials per method and condition.
Table~\ref{tab:otherprecision} reports generated-response counts at
$\eps=.01$ and $.05$ for the nearby-temperature, quantization, narrative,
and larger-temperature comparisons.

\begin{figure}[H]
\centering
\captionsetup[subfigure]{font=small,labelfont=normalfont,justification=centering,skip=2pt}
\begin{subfigure}[t]{.49\linewidth}
\centering
\includegraphics[width=\linewidth]{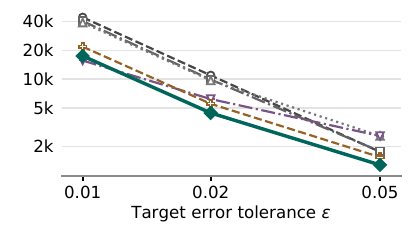}
\caption{Generated responses}\label{fig:precision-responses}
\end{subfigure}\hfill
\begin{subfigure}[t]{.49\linewidth}
\centering
\includegraphics[width=\linewidth]{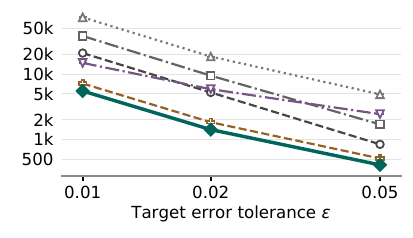}
\caption{Requested comparisons}\label{fig:precision-judgments}
\end{subfigure}
\par\vspace{2pt}
\includegraphics[width=\linewidth]{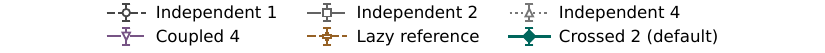}
\caption{Resources required to reach different error tolerances on E2E 0.5B.
Requested comparisons are counted before caching.
All procedures use the same stopping rule at $95\%$ confidence. Error bars
show one Monte Carlo standard error over repeated trials.}
\label{fig:precision}
\end{figure}

At the finest tolerance,
$\eps=.01$, Coupled 4 reduces the generated-response count on three of the
four nearby-temperature Qwen pools relative to Crossed 2,
as shown in Table~\ref{tab:otherprecision}.
Figure~\ref{fig:precision} shows how the resource counts change with
precision on E2E 0.5B.

\begin{table}[H]
\centering
\caption{Mean generated responses at the two additional precision levels,
averaged over 256 trials per setting.}
\label{tab:otherprecision}
\fontsize{8}{9}\selectfont
\setlength{\tabcolsep}{4pt}
\renewcommand{\arraystretch}{1.05}
\begin{tabular*}{\linewidth}{@{\extracolsep{\fill}}lcccccc@{}}
\toprule
Condition & \shortstack{Independent\\1} & \shortstack{Independent\\2} & \shortstack{Independent\\4} & \shortstack{Coupled\\4} & \shortstack{Lazy\\reference} & \shortstack{\textbf{Crossed 2}\\\textbf{(default)}}\\
\midrule
\multicolumn{7}{@{}l}{\textbf{$\eps=0.01$}}\\
\specialrule{.3pt}{1.5pt}{1.5pt}
E2E 0.5B & 43,822 & 40,049 & 38,652 & 15,580 & 21,691 & \textbf{17,373}\\
E2E 1.5B & 35,002 & 31,046 & 29,234 & 12,826 & 11,815 & \textbf{10,036}\\
CommonGen 0.5B & 43,822 & 41,988 & 40,716 & 18,236 & 28,407 & \textbf{21,201}\\
CommonGen 1.5B & 41,190 & 36,917 & 35,544 & 14,432 & 19,335 & \textbf{15,477}\\
8-bit primary & 38,940 & 35,701 & 35,760 & 23,408 & 43,038 & \textbf{27,806}\\
8-bit replication & 38,066 & 34,891 & 34,632 & 22,358 & 42,604 & \textbf{26,871}\\
Long narrative & 40,538 & 36,898 & 36,302 & 20,632 & 43,299 & \textbf{25,772}\\
Larger temperature & 38,686 & 35,984 & 36,750 & 27,786 & 51,527 & \textbf{31,499}\\
\midrule
\multicolumn{7}{@{}l}{\textbf{$\eps=0.05$}}\\
\specialrule{.3pt}{1.5pt}{1.5pt}
E2E 0.5B & 1,752 & 1,772 & 2,560 & 2,560 & 1,544 & \textbf{1,281}\\
E2E 1.5B & 1,402 & 1,536 & 2,560 & 2,362 & 1,322 & \textbf{1,280}\\
CommonGen 0.5B & 1,754 & 1,794 & 2,566 & 2,560 & 1,699 & \textbf{1,325}\\
CommonGen 1.5B & 1,673 & 1,632 & 2,560 & 2,560 & 1,519 & \textbf{1,280}\\
8-bit primary & 1,597 & 1,577 & 2,560 & 2,560 & 2,027 & \textbf{1,523}\\
8-bit replication & 1,558 & 1,553 & 2,560 & 2,560 & 2,017 & \textbf{1,509}\\
Long narrative & 1,660 & 1,648 & 2,560 & 2,560 & 2,114 & \textbf{1,488}\\
Larger temperature & 1,614 & 1,603 & 2,560 & 2,560 & 2,267 & \textbf{1,536}\\
\bottomrule
\end{tabular*}
\end{table}

\paragraph{Resource prices.}
For a block score $S$ with range width $R$, Theorem~\ref{thm:sequential}
relates the expected number of blocks to
$[\Var(S)+R\eps]\eps^{-2}L$. Larger groups trade more responses per block
for lower variance, which becomes more valuable as the error tolerance
shrinks. Let $c_{\rm out}$ and $c_{\rm judge}$ denote the prices of a
response and a symmetrized judgment. The expected total cost is
\begin{equation}
c_{\rm out}\,\E[\text{generated responses}]+c_{\rm judge}\,\E J.
\label{eq:pricedcost}
\end{equation}
For Crossed 2, this is at most $(4c_{\rm out}+2p c_{\rm judge})\E N$.
On E2E 0.5B at $\eps=.01$, Crossed 2 uses 17,373 generated responses and 4,181
distinct judgments, while Coupled 4 uses 15,580 generated responses and
7,264 distinct judgments. Their costs are equal at
$c_{\rm judge}/c_{\rm out}\simeq.582$. Crossed 2 has lower total cost
above this ratio, and Coupled 4 below it.

Under this cost model, the mean resource counts in
Table~\ref{tab:wildbench-cost} imply $12.6$--$14.8\%$ lower total evaluation
cost for crossed comparison than the best independent baseline on
GPT-judged WildBench with Mistral Small 3 (24B).

\paragraph{Online timing.}
To relate resource counts to elapsed time, Table~\ref{tab:computation}
separates generation and judgment time for the online evaluations in
Table~\ref{tab:online}. Both stages take less time for Crossed 2.
A matched timing check gave nearly equal elapsed times for shared and
independent Gumbel sampling.

\begin{table}[H]
\centering\small
\caption{Stage times for the online evaluations in Table~\ref{tab:online}. Total time includes generation, judgment, and the remaining evaluation overhead. Model loading is excluded.}
\label{tab:computation}
\begin{tabular}{lrrr}
\toprule
Method & Generation (s) & Judging (s) & Total (s)\\
\midrule
Crossed 2 & 510.9 & 24.7 & 536.7\\
Independent 2 & 678.3 & 123.4 & 803.1\\
\bottomrule
\end{tabular}
\end{table}

\end{document}